\documentclass[sigconf,10pt,nonacm,balance=false]{acmart}

\setcopyright{none}
\renewcommand\footnotetextcopyrightpermission[1]{}
\usepackage{booktabs}
\usepackage{graphicx}
\usepackage{microtype}
\usepackage{array}
\usepackage{placeins}
\usepackage{tikz}
\usetikzlibrary{arrows.meta,decorations.pathreplacing,positioning}

\newcolumntype{C}[1]{>{\centering\arraybackslash}m{#1}}

\title{Can Today's Communication Technologies Support Tomorrow's Connected and Automated Vehicles?}

\author{Yuankai He}
\affiliation{\institution{University of Delaware}\country{United States}}
\email{willhe@udel.edu}

\author{Zixuan Wang}
\affiliation{\institution{University of Delaware}\country{United States}}
\email{zxwang@udel.edu}

\author{Arpan Bhattacharjee}
\affiliation{\institution{University of Delaware}\country{United States}}
\email{arpan@udel.edu}

\author{Humberto La Roche}
\affiliation{\institution{Cisco Systems}\country{United States}}
\email{hlaroche@cisco.com}

\author{Weisong Shi}
\affiliation{\institution{University of Delaware}\country{United States}}
\email{weisong@udel.edu}

\usepackage{flushend}

\begin{document}

\begin{abstract}
Intelligent transportation system (ITS) and connected vehicle (CV)
applications exchange compact SAE J2735 messages as independent updates.
Connected and automated vehicle (CAV) applications also use correlated
operations that generate bursts or streams in either direction. Studies of
individual applications leave a broader question. Can today's communication
technologies support tomorrow's connected and automated vehicles?

We investigate this question with controlled real-vehicle measurements in
two deployments. One uses commercial LTE C-V2X direct communication over PC5.
The other uses private 5G NR communication over Uu. The Intersection Programming Interface
(IPI) supports independent J2735 messages and lets developers reuse
operation handling across both paths. Endpoint clock drift led us to measure
round-trip time (RTT) on the sender's clock. We report completion within
selected RTT thresholds over all issued cycles and receiver-validated
directional goodput. We vary serialized frame size on PC5 and
application-object size on Uu. The experiments also vary direction, radio
conditions, adapter, time-division duplex (TDD) configuration, traffic
load, and endpoint interruption.

Three insights follow. First, the measured PC5 path supports compact J2735
messages within a limited payload and coverage envelope. Second, object
size, direction, radio conditions, and network load affect whether CAV
communication meets its time budget. Third, future radios and networks must
support bursts and streams in both directions within application deadlines.
In the measured 5G path, the configuration with more nominal uplink
allocation had higher RTTs for large uploads and lower sustained goodput in
both directions. Continuing uploads also reduced timely completion of short
exchanges.
\end{abstract}

\maketitle
\pagestyle{plain}

\section{Introduction}
\label{sec:introduction}

Connected vehicles (CVs), including human-driven vehicles, and connected and
automated vehicles (CAVs) depend on information beyond their own sensors. An
occluded road user, a traffic-signal state, or a cooperative maneuver plan may
be known only to another vehicle or roadside infrastructure. Any of these facts
can change a driving decision.
Vehicle-to-everything (V2X) and fifth-generation (5G) communication are
therefore expected to deliver this information to human drivers and automated
driving systems \cite{etsi122186r19,one6g2025overview}.

This dependence creates two communication workload classes. CV and intelligent
transportation system (ITS) applications use compact SAE International J2735
messages as independent updates. CAV applications also require correlated,
stateful operations for cooperative perception, planning, maneuver
coordination, and remote assistance. These operations may produce an
event-triggered burst or a continuing stream in either direction. Thus, the two
classes differ in object size, direction, duration, and deadline, yet multiple
applications may compete for the communication resources available to one
vehicle.

Testing readiness therefore requires application-level evaluation of both
workload classes. A radio or message standard by itself does not establish
whether a complete application exchange meets its requirement. Existing field
studies characterize selected applications and paths, but they do not determine
when both workload classes meet their requirements across direct and
network-assisted communication. This unresolved boundary leads to our central
question:
\emph{Can today's communication technologies support tomorrow's connected and
automated vehicles?}
We study that question in two deployed paths. At what object size or operating
condition does each path miss a selected communication target for response
time, completion, or directional goodput?

To locate these operating boundaries, we conduct a controlled real-vehicle
study of two communication paths commonly proposed for these roles. Commercial
Long-Term Evolution cellular V2X (LTE C-V2X) over PC5 provides direct exchange
between nearby devices. Private 5G New Radio (NR) over Uu provides
network-assisted exchange through the radio access network. A cross-path study
also requires both workload classes to retain the same application meaning.
We therefore introduce the Intersection Programming Interface (IPI), which
represents them through one application contract. For example, a vehicle
requesting planning assistance can match a progress update or a final result
to the original request under either path binding. The same interface also
carries independent J2735 messages without adding operation state.

The controlled comparisons vary complete PC5 frame size, Uu object size,
direction, transport adapter, radio condition, and deployed time-division
duplex (TDD) configuration. Additional experiments introduce continuing
traffic, concurrent demand, and endpoint interruption. The PC5 campaign verifies
standard-message reception and reports the fraction of issued requests answered
before timeout. The endpoint clocks drifted unpredictably, including after
disconnection, so we use the sender's clock to measure round-trip time (RTT).
We report completion within explicit RTT thresholds and receiver-validated
goodput. These measurements characterize communication cycles. One-way
latency and full application safety deadlines require different measurements.

This paper makes two contributions:
\begin{itemize}
  \setlength{\itemsep}{1pt}
  \setlength{\parskip}{0pt}
  \setlength{\parsep}{0pt}
  \item \textbf{A controlled real-vehicle measurement study of two deployed
  communication paths.} The IPI-to-SPaT experiment verifies standard J2735
  reception; IPI Cooperative Service sweeps report the direct path's joint
  frame-size and coverage limit. Uu experiments identify when CAV operations
  miss selected RTT and directional-goodput requirements.
  \item \textbf{A unified CV/CAV application protocol.} IPI combines typed or
  pre-encoded J2735 messages with correlated CAV operations behind one contract.
  Its path-specific bindings preserve those application semantics over PC5 and
  Uu so developers can reuse operation handling across services and paths.
\end{itemize}

The measurements yield three insights for CV/ITS, CAV, and radio and
mobile-network researchers:
\begin{enumerate}
  \setlength{\emergencystretch}{1em}
  \renewcommand{\labelenumi}{\arabic{enumi})}
  \setlength{\itemsep}{1pt}
  \setlength{\parskip}{0pt}
  \setlength{\parsep}{0pt}
  \item \textbf{The measured commercial direct V2X path has a limited payload
  and coverage envelope.} The IPI-to-SPaT bridge delivered standard J2735 SPaT
  messages. Separate IPI Cooperative Service sweeps showed that compact frames
  remained available at field points where larger frames failed.
  \item \textbf{CAV developers must account for application object size,
  transfer direction, radio conditions, and network load when designing
  safety-critical applications.} In the measured 5G path, these factors
  affect whether an operation meets its RTT threshold.
  \item \textbf{Future radios and networks for CAVs must support bursts and
  streams in both directions within application deadlines.} In the measured 5G
  implementation, compact exchanges concealed a large-upload penalty under
  one configuration, and continuing uploads reduced timely completion of
  short service exchanges.
\end{enumerate}

\section{Related Work}
\label{sec:related}

\begin{figure*}[!t]
  \centering
  \includegraphics[width=0.92\textwidth]{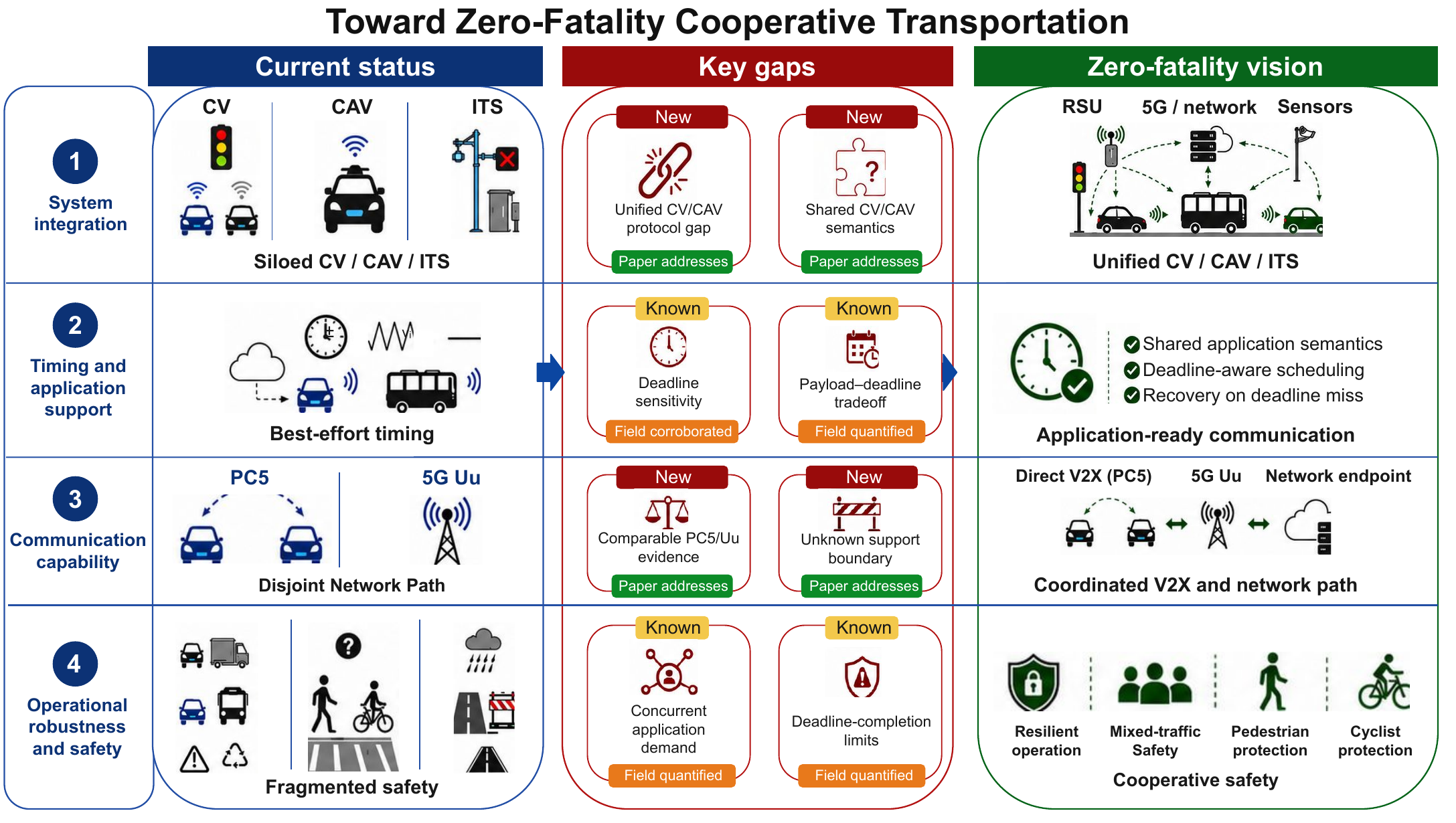}
  \caption{Foundations and missing capabilities for cooperative
  transportation. Existing technologies address individual message,
  application, and path functions; the middle column identifies the common
  application integration and cross-path evidence that remain missing.}
  \Description{A three-column, four-row diagram connects current CV, CAV, and
  ITS communication to missing application integration and field evidence,
  then to deadline-aware, coordinated, and resilient cooperative transport.}
  \label{fig:rw-gap}
\end{figure*}

Answering the readiness question requires a common workload representation and
comparable application-level evidence on both communication paths. Prior work
provides message standards, network procedures, CAV systems, and path-specific
measurements. Figure~\ref{fig:rw-gap} organizes these foundations and the
remaining gap: the reviewed work does not apply one contract and common
completion criteria to both workload classes over direct and network-assisted
paths.

\textbf{Standards and platforms.}
Standards and application platforms define complementary layers of cooperative
communication. At the message layer, SAE International J2735 supplies a shared
vocabulary for
safety, road-user, map, signal, and priority messages
\cite{saej2735_2020}. At the network layer, the Third Generation Partnership
Project (3GPP) defines
PC5 and Uu communication, and its V2X Application Enabler specifies
registration, delivery, continuity, session, and resource procedures
\cite{etsi123287r18,etsi123286r18}. At the edge, the European
Telecommunications Standards Institute (ETSI) Multi-access Edge Computing V2X
Information Service specifies path provisioning, predicted quality of service,
publication, and subscription \cite{etsimec030}. At the deployment layer,
architectures and platforms from the 5G Automotive Association, ETSI, V2X Hub,
and CARMA connect
vehicles, infrastructure, and application endpoints to selected functions
\cite{fivegaa2020architecture,etsi302665,usdotv2xhub,usdotcarma}.

Together, these efforts provide complementary functions, but they do not define
one common application contract. J2735 defines interoperable message formats,
not the lifecycle of a correlated CAV operation. The 3GPP and ETSI procedures manage
communication sessions and information exchange but leave the application
object and operation state to the application. A common CV/CAV evaluation
therefore needs a contract that combines byte-preserved J2735 content with
request, update, completion, rejection, and expiration state. It must retain
that meaning across implemented PC5 and Uu bindings.

\textbf{CAV systems and middleware.}
Application-specific CAV systems expose the same contract gap while
demonstrating the value of exchanging larger, structured objects.
Edge-Assisted Multi-Vehicle Perception (EMP) and AutoCast
select cooperative-perception information for transmission
\cite{zhang2021emp,qiu2022autocast}. VIPS, VI-Map, and SOAR return fused
perception, compact maps, or infrastructure results
\cite{shi2022vips,he2023vimap,shi2024soar}. These systems exchange features,
detections, trajectories, and control state according to the object sizes and
deadlines of one target application.

Other systems optimize application timing or path choice. The Dynamic
Deadline-Driven system (D3) schedules operators in an autonomous-driving
pipeline against end-to-end deadlines \cite{gog2022d3}. Tentacles adapts
network choice and data quality and invokes fallback when a result is late
\cite{wu2024tentacles}. AutowareV2X
selects the fresher collective-perception message received over Wi-Fi or LTE
\cite{asabe2024autowarev2x}. These systems make application-aware decisions,
but each defines its object, operation identity, timing state, and outcome for
the target application. Consequently, they do not provide one contract for both
independent CV/ITS messages and correlated CAV operations.

\textbf{Direct and network-assisted field evidence.}
A common contract enables comparison, but completion also depends on the
communication path; field studies therefore examine direct PC5 and
network-assisted Uu. SEE-V2X and fragmented-image studies
evaluate awareness and perception on the direct path. Tests by the National
Institute of Standards and Technology, hardware-in-the-loop experiments, and
CooperScene examine interoperability or control
\cite{mo2025seev2x,ku2022adaptive,song2024nist,zhan2026hil,wu2026cooperscene}.
Collectively, this evidence shows that packet reception can overstate
application completion when one late or missing fragment invalidates an
object.

Network-assisted studies examine the complementary Uu path. Vehicle-upload,
teleoperation, and TARGET-X trials report throughput, frame latency, freshness,
application quality, or endpoint behavior
\cite{carpenter2023multimodal,kakkavas2022teso,fezeu2025teleoperating,nasreddine2026targetx}.
The Next Generation Mobile Networks Alliance identifies implementation and
interoperability requirements for balanced and uplink-oriented
time-division-duplex frames \cite{ngmn2021tdd}. One recent cross-path baseline
is a 40-km private 5G standalone corridor that evaluates six Cooperative ITS
scenarios over PC5 and Uu across speed and density conditions
\cite{demircioglu2026corridor}.

Across these empirical studies, objects, denominators, and timing criteria
differ. Their results therefore do not directly locate the operating boundary of both
workload classes under common completion criteria across direct PC5 and
network-assisted Uu. IPI provides the shared application representation needed
for that comparison. The field study in this paper uses IPI to retain every
issued request and evaluates object size, direction, radio condition,
continuing traffic, concurrent demand, and interruption against selected
application-level thresholds.

\section{IPI Protocol Design}
\label{sec:ipi}

IPI supplies the common representation identified in Section~\ref{sec:related}.
One interface exposes a message profile for independent J2735 updates and an
operation profile for correlated CAV requests, updates, and outcomes. Both use
a common envelope for identity, source, time, intersection, communication path,
and content. The reference implementation serializes and parses both profiles,
while path-specific bindings carry their records over PC5 or Uu.

For a planning or perception service, the receiving application needs to
know which request a result belongs to and whether the operation is still
active or has ended. IPI defines correlation and operation outcomes once so
service developers can reuse the same handling in both path bindings.
The communication probes exercise complete request/response cycles. The
implementation tests described below check the richer lifecycle separately.

\textbf{Independent-message and correlated-operation profiles.}
The message profile represents the independent CV and ITS update class. It
carries one J2735 message without adding generic IPI operation state. Any
identifiers defined by J2735 remain inside that message. Typed helpers cover
Basic Safety Message (BSM), Personal Safety
Message (PSM), Map Data (MAP), Signal Phase and Timing (SPaT), Signal Request
Message (SRM), and Signal Status Message (SSM). A byte-preserving form adds a
one-byte type and four-byte length to a complete pre-encoded message. It
therefore retains deployed J2735 bytes without adding operation state.

The operation profile represents correlated CAV interactions. This profile adds
the
association and outcome information required by perception, planning, and
control. A request starts an operation, and updates carry
intermediate content. A completion returns a successful terminal result. A
rejection reports refusal or unsuccessful termination. Every record carries
a correlation identifier that joins it to the initiating request. An
application-session identifier groups continuing interactions, and an
expiration field marks stale work. Registration, heartbeat, telemetry, and
termination manage that application session. Typed content uses defined
encodings for known CAV objects. Opaque content instead carries an externally
defined object together with its service class.

IPI distinguishes the application session from the transport lease because an
operation can outlive one transport connection. The fixed-width
application-session identifier therefore groups CAV operations across
transport reconnections and path bindings. The optional textual IPIS identifier
names the active transport lease. When both identifiers occur, the runtime
binds the operation to that lease without comparing their bytes because they
occupy separate namespaces. Correlation identifiers distinguish concurrent
operations. Both PC5 and Uu preserve these fields in their respective wire
encodings.

\textbf{Protocol boundary and bindings.}
The two profiles define application meaning, and each path binding supplies a
concrete representation and delivery method. The PC5 binding maps the
operation fields into a size-bounded J2735 regional Unaligned Packed Encoding
Rules (UPER) profile. A versioned \texttt{IP5X} record carries the complete
message. The Uu binding begins each operation record with the
\texttt{IPIO} marker and an explicit version. Its current version uses
four-byte lengths for typed content, application objects, and task identifiers.
This representation carries the evaluated 2-MiB Uu objects without
application-level chunking. The PC5 representation preserves the same
application meaning under its smaller path limit.

After serialization, the Transmission Control Protocol (TCP)
adapter~\cite{rfc9293tcp} adds a four-byte frame length. The Message Queuing
Telemetry Transport (MQTT) 3.1.1 adapter~\cite{oasis2014mqtt} places one record
in a Quality of Service (QoS)~0 publication. Raw User Datagram Protocol (UDP)
carries one record in one
datagram, whereas fragmented UDP divides a record into the evaluated 1,400-B
adapter fragments. Delimitation, fragmentation,
retransmission, congestion control, security, admission, and scheduling remain
functions of the selected adapter and path. Thus, PC5 and Uu preserve
common operation semantics without requiring identical serialized bytes.

Table~\ref{tab:ipi-architecture} summarizes this separation between the common
contract, its two profiles, and their path bindings.

\begin{table}[t]
  \caption{IPI profiles, retained information, and path bindings.}
  \label{tab:ipi-architecture}
  \centering
  \footnotesize
  \setlength{\tabcolsep}{3.3pt}
  \renewcommand{\arraystretch}{1.04}
  \begin{tabular}{@{}>{\raggedright\arraybackslash}p{0.25\columnwidth}>{\raggedright\arraybackslash}p{0.68\columnwidth}@{}}
    \toprule
    Component & Function and retained information \\
    \midrule
    IPI contract & One interface for compact CV/ITS messages and correlated CAV operations \\
    Message profile & Type, length, and typed or pre-encoded J2735 content; no operation state \\
    Operation profile & Request, update, completion, or rejection with session, correlation, status, and expiration \\
    Common envelope & Identity, source, time, intersection, communication path, and typed or opaque content \\
    PC5 binding & J2735 regional UPER profile inside a versioned \texttt{IP5X} record; bounded by the direct-path interface \\
    Uu bindings & Versioned \texttt{IPIO} operation record through length-prefixed TCP, MQTT QoS~0, raw UDP, or fragmented UDP \\
    \bottomrule
  \end{tabular}
\end{table}

\textbf{Reference implementation and evidence.}
The C++17 reference implementation publishes messages, invokes operations,
retrieves correlated responses, and maintains sessions through a common
\texttt{IpiInterface}. Tests verify profile serialization, session and
correlation invariants, malformed-input rejection, current and retained Uu
encodings, PC5 framing, and broker-backed exchange with a 2-MiB operation object.
Section~\ref{sec:setup} next instantiates both bindings on the vehicle, and
Section~\ref{sec:results-functional} quantifies their current representation
cost.

\section{System Design and Experimental Setup}
\label{sec:system-design}
\label{sec:setup}

The evaluation serializes both workload classes with IPI and carries each record
over direct PC5 or network-assisted Uu. It distinguishes functional J2735
reception, complete request/response cycles, and exact directional transfers
because these measurements answer different questions about communication. We report each
measurement layer in its native unit. Sizes use bytes (B) and the binary
multiples kibibytes (KiB) and mebibytes (MiB); link rates use decimal Mbit/s.

The two paths represent the communication roles emphasized by the 3GPP V2X
architecture~\cite{etsi123287r18}. PC5 supports local exchange between a
vehicle and nearby vehicles or roadside infrastructure. Uu carries traffic
through a radio access network and mobile core to an application endpoint. This
study evaluates one commercial implementation of each role on the same
autonomous vehicle. The private network used one physical UE on a dedicated
channel without ambient user traffic. The campaigns measured PC5 and Uu
separately and characterize those deployments.

\subsection{Testbed and Measured Paths}

\begin{figure*}[t]
  \centering
  \includegraphics[width=0.92\textwidth]{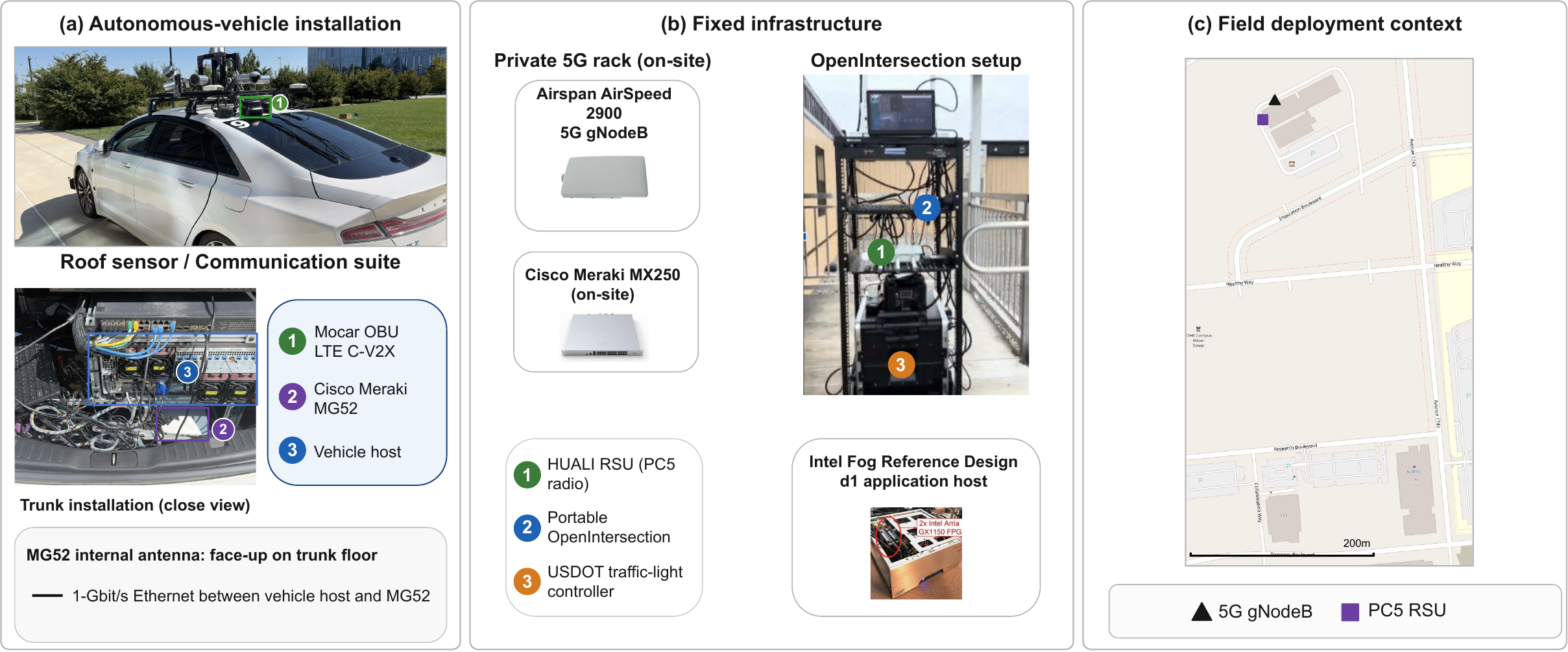}
  \caption{Physical testbed. (a) The autonomous vehicle carries the Mocar OBU,
  5G gateway, and vehicle host. (b) The fixed installation contains the gNodeB,
  MX250, HUALI RSU, intersection equipment, and d1 host. (c) The map locates the
  gNodeB and PC5 RSU. Map data \copyright\ OpenStreetMap contributors.}
  \Description{Three panels show the vehicle installation, fixed private-5G
  and intersection equipment, and the gNodeB and roadside-unit locations.}
  \label{fig:testbed-overview}
\end{figure*}

To measure both communication roles on one vehicle, the testbed connects the
vehicle host to the same application endpoint, d1, through separate PC5 and Uu
equipment.
Figure~\ref{fig:testbed-overview} shows the autonomous vehicle and fixed
infrastructure. The vehicle host generates each IPI workload and records RTT. A
Mocar on-board unit (OBU) exchanges PC5 traffic with a HUALI roadside unit
(RSU)~\cite{huali2021certification}. The Uu path uses a Cisco Meraki
MG52~\cite{cisco2026mg52} or GL.iNet GL-X3000~\cite{glinet2026glx3000}
gateway with an outdoor Airspan AirSpeed 2900 5G base station
(gNodeB)~\cite{airspan2022airspeed}. The d1 application endpoint
connects directly to the RSU for PC5 and to the on-site Cisco Meraki MX250 for
Uu. The private 5G deployment uses Cisco's packet core; a remote Cisco Meraki
MX68CW supports management, while user traffic follows the local Uu path
through the MX250 to d1
\cite{cisco2025private5g,cisco2026mx250,cisco2026mx68}.

Within this physical deployment, both paths carry serialized IPI records. The
PC5 evaluation begins with standard J2735 callbacks to establish message
interoperability. Its frame-size and field campaigns then use the IPI Cooperative
Service profile. The vendor custom-data adapter places one complete IPI request
in packet type \texttt{0x1b}, and the RSU returns a correlated IPI completion.
Each nonzero 256--2,048-B condition uses the configured complete frame size in
both directions. The zero control instead produces a valid 51--55-B frame. The
installed vendor interface accepts at most 4,080~B per submitted application
packet.

The network-assisted path carries the same IPI operation model in its Uu
encoding. The adapters cover direct connections (TCP), publish/subscribe
(MQTT), and datagrams (UDP). The TCP and MQTT 3.1.1 QoS~0 adapters use persistent connections
established before the RTT timer starts. TCP places a four-byte length before
each IPI record and uses exact-length reads; neither endpoint sets
\texttt{TCP\_NODELAY}. The MQTT broker and application receiver are colocated on
d1, and the broker sets \texttt{TCP\_NODELAY} on accepted sockets. Each MQTT
request topic had one responder. Raw UDP
carries one IPI record per datagram. The fragmented-UDP adapter instead limits
each datagram payload to 1,400~B and reassembles a complete record before
returning a response.

\begin{figure*}[t]
  \centering
  \includegraphics[width=0.76\textwidth]{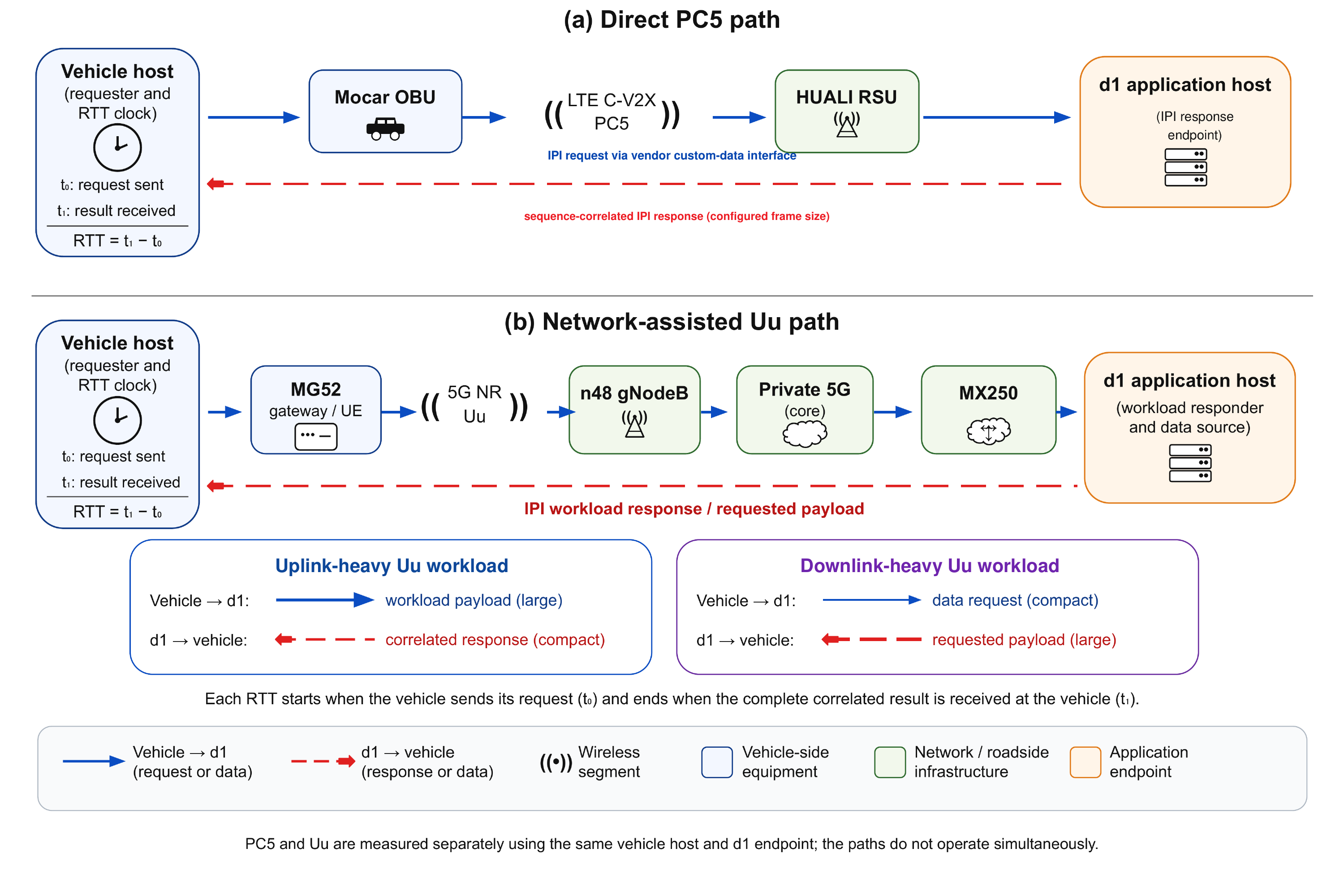}
  \caption{IPI paths and sender-side RTT. (a) PC5 carries a J2735-bound request
  through the vendor custom-data interface and returns a sequence-correlated
  response. (b) Uu carries either a vehicle-originated object and compact
  acknowledgment or a compact request and complete returned object. The paths
  were measured separately.}
  \Description{Two panels expand the physical testbed into the measured PC5 and
  Uu data paths. They show the vehicle host, OBU or gateway, radio path,
  roadside or network infrastructure, d1 endpoint, workload directions, and
  sender-side round-trip timing boundary.}
  \label{fig:measurement-paths}
\end{figure*}

These adapters carry two directional cycles. An uplink-heavy cycle sends a
vehicle-originated application object and returns a compact acknowledgment
after d1 decodes it. A downlink-heavy cycle sends a compact vehicle request and
ends after the vehicle validates the returned object's sequence, size, and
checksum. Figure~\ref{fig:measurement-paths} expands both paths and their
sender-side timing boundaries. PC5 and Uu are measured separately with the same
vehicle host and d1 endpoint.

The private 5G deployment contains one physical CAV user equipment (UE), a
dedicated radio, and a clean 40-MHz NR n48 channel. No ambient users or traffic
were present. Thus, all measured application demand came from the experiments.
The background streams and 1--100 logical clients run behind that UE. The d1
endpoint uses a direct wired connection. The radio uses 30-kHz subcarrier
spacing and time-division duplex (TDD). Its
established 70/20/10 profile allocates 70\%, 20\%, and 10\% of its frames to
downlink, uplink, and dynamic use. The 40/40/20 profile doubles the nominal
fixed uplink share. A same-location GL-X3000 campaign evaluates both profiles,
both object directions, and exact 50-MiB transfers. During these measurements,
Cell~1 was locked and Cell~2 served every block without handoff. Earlier
controls with both cells enabled also kept the UE on Cell~2 and produced no
measurable performance difference. Distributed-unit counters record the radio
context.
Endpoint logs provide RTT and goodput.

\begin{figure}[t]
  \centering
  \includegraphics[width=0.92\columnwidth]{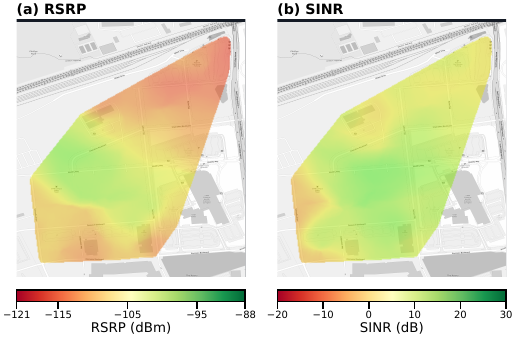}
  \caption{Continuous-drive n48 survey from a Samsung 22. The maps show
  interpolated (a) RSRP and (b) SINR over the same three-drive boundary. Map
  data \copyright\ OpenStreetMap contributors.}
  \Description{Two OpenStreetMap panels show interpolated RSRP and SINR from
  three continuous drive segments recorded by a Samsung 22 handset.}
  \label{fig:signal-survey}
\end{figure}

Stationary gateway records describe the radio condition at each workload
location. A separate Samsung 22 running G-NetTrack Pro records radio conditions
during three continuous drives. After removal of one interval in which the
radio values remained frozen for more than 5~s, the drive survey retains 1,178
n48 records. Reference Signal Received Power (RSRP) spans $-121$ to $-88$~dBm,
and
Signal-to-Interference-plus-Noise Ratio (SINR) spans $-20$ to 30~dB.
Figure~\ref{fig:signal-survey} maps both metrics over the driven area. We report
their values directly because the U.S. Federal Communications Commission
coverage framework specifies rate, loading, and cell-edge criteria rather than
a universal minimum RSRP \cite{fcc2021bdc,fcc2025bdcmaps}. The continuous drive
survey provides the area context, while each stationary Uu workload retains its
own reported radio condition. The moving PC5 records retain vehicle
coordinates because the installed PC5 devices do not expose RSRP or SINR.

The evaluation combines this radio context with separate metrics for
request/response cycles and sustained transfers. Endpoint clocks were not
synchronized, so one-way delay would mix clock offset and drift with
communication time. Drift was unpredictable and could begin as soon as the
endpoints lost their connection. Every request/response timer uses one monotonic
vehicle clock. The ratio
$N_{\mathrm{resp}}/N_{\mathrm{issued}}$ is the fraction of issued requests that
receive a valid, sequence-matched response before the configured timeout.
For threshold $B$, $C_{\mathrm{RTT}}(B)=N_{\leq B}/N_{\mathrm{issued}}$ denotes
the fraction of issued requests answered within $B$. Failures and responses
later than $B$ remain in the denominator. The metric answers whether an
issued request returned a valid response within its communication budget.
The 50th, 95th, and 99th percentiles (p50, p95,
and p99) describe received responses only. Bulk-transfer goodput is the number
of receiver-validated application bytes divided by receiver elapsed time.

The standard SPaT and BSM callbacks establish one-way interoperability but do
not provide synchronized one-way timing. The PC5 frame-size and field campaigns
therefore use request/response cycles to report the percentage answered before
timeout and the RTT among received responses. For an IPI request followed by
an acknowledgment or returned object, this RTT covers the complete
communication cycle.

\subsection{Application Requirements and Workloads}

Table~\ref{tab:application-envelopes} maps representative CV and CAV
requirements to the measured IPI workloads. Complete request/status and
request/returned-object exchanges match the communication boundary of the
corresponding published cycles. Other probes use the reported object sizes,
directions, and time budgets to stress the communication path. Endpoint work
in the timed probes consists of parsing and validation. Application
processing and vehicle response lie outside the measured cycle.

The selected applications cover four communication behaviors. The compact
workload represents periodic signal and collision updates. Cooperative-maneuver
protocols exchange reciprocal event-triggered bursts. In a CAV data-return
exchange, the vehicle sends a compact request and the endpoint returns a
perception, planning, or control object. Remote support combines sustained
vehicle-originated video with downlink control traffic. Fault reports and
planning updates can introduce bursts in either direction during that
continuing traffic. These traffic patterns may share the communication
resources available to one vehicle while differing in object size, direction,
duration, and deadline.

\begin{table*}[t]
  \caption{Application requirements and corresponding IPI workload probes.
  Object sizes exclude transport and security bytes.}
  \label{tab:application-envelopes}
  \centering
  \scriptsize
  \setlength{\tabcolsep}{2.4pt}
  \renewcommand{\arraystretch}{1.00}
  \begin{tabular}{@{}p{0.17\textwidth}p{0.27\textwidth}p{0.25\textwidth}p{0.25\textwidth}@{}}
    \toprule
    Application and source & Published pattern and requirement & IPI probe & Measured comparison \\
    \midrule
    Traffic-signal and collision warnings~\cite{nhtsa2005vsc} & 0.2--0.5~KiB periodic updates at 10~Hz; about 100-ms one-way latency & SPaT/BSM callbacks, 0.25-KiB PC5 frames, and PC5 route at 5~Hz & Functional reception and percentage of requests answered before timeout \\
    Emergency-vehicle signal priority~\cite{nhtsa2005vsc,saej2735_2024} & 0.3--1-KiB SRM request and SSM status; about 1-s two-way latency & 0.5-KiB PC5 and 1-KiB Uu cycles & Complete request/status cycle by 1~s \\
    Automated intersection crossing~\cite{fivegaa2023usecases} & Recurring SPaT, MAP, vehicle state, and plan; 10~ms and 99.9999\% & 0.25--1-KiB IPI cycles & 10-ms response-cycle stress test \\
    Cooperative emergency maneuver~\cite{etsi122186r19} & 2--12-KiB reciprocal burst; 3--10~ms and 99.99--99.999\% & 2-KiB PC5 and 8--16-KiB Uu cycles & 3- and 10-ms response-cycle stress tests \\
    CAV data-return exchange~\cite{fivegaa2023usecases} & Compact request and returned object; 100~ms and 99.9\% & 1--500-KiB downlink-heavy cycles & Direct request/returned-object comparison \\
    Fault-triggered remote support~\cite{fivegaa2023usecases} & 32-Mbit/s vehicle video at 100~ms and 99\%; commands at 20~ms and 99.999\% & Directional goodput and 1-KiB foreground cycle under load, demand, and restart & Validated uplink rate and response-cycle stress test \\
    \bottomrule
  \end{tabular}
\end{table*}

To locate these application boundaries, PC5 tests use complete frames through
2~KiB at stationary field points and during four route runs. Uu tests use
vehicle-originated objects through 2~MiB, returned objects through 500~KiB, and
exact 50-MiB directional transfers. These objects include 19.2--24.4-KiB
V2X-Radar detections. Separate Uu comparisons vary TCP, MQTT, raw UDP,
fragmented UDP, requested QoS labels, deployed TDD configurations, and
gateways. Coexistence and recovery tests add one to four sustained streams,
1--100 logical clients behind one UE, and 10-s endpoint interruptions.

Each request/response client waits for a response or timeout before issuing its
next request, and every issued request remains in the reported denominator.
Each controlled comparison reports its operating conditions and evaluates the
measured cycle against an explicit application boundary.
Section~\ref{sec:results} quantifies IPI
representation cost before locating those path and workload boundaries.

\section{Experiment Results}
\label{sec:results}

Before comparing the communication paths, we quantify the representation cost
of the shared IPI contract. The PC5 and Uu measurements then locate response
boundaries with one foreground workload at a time. Subsequent experiments add
continuing streams, concurrent clients, and endpoint interruption. Every
reported completion percentage retains all issued requests in its denominator.

\subsection{IPI Representation Cost}
\label{sec:results-functional}

The representation experiment compares IPI profile-record fields with the
application content they carry. The message profile represents typed BSM, PSM,
MAP, SPaT, SRM, and SSM content, as well as byte-exact pre-encoded J2735
messages. The operation profile adds session, correlation, service class,
status, timing, and outcome fields to CAV requests and results.
Table~\ref{tab:ipi-validation} reports only the profile record. Its values
exclude the common IPI envelope and adapter-specific framing.

\begin{table}[t]
  \caption{Measured IPI profile-record representation cost. $P$ is the preserved J2735 message length.}
  \label{tab:ipi-validation}
  \centering
  \scriptsize
  \setlength{\tabcolsep}{2.0pt}
  \begin{tabular}{@{}p{0.40\columnwidth}C{0.16\columnwidth}C{0.17\columnwidth}C{0.18\columnwidth}@{}}
    \toprule
    IPI profile and workload & Profile-record fields (B) & Content (B) & Total (B) \\
    \midrule
    CV message: preserved J2735 & 5 & $P$ & $P+5$ \\
    CAV operation: planning request & 68 & 0 & 68 \\
    CAV operation with object & 83--86 &
    \shortstack{256 \\ 1,024 \\ 4,096} &
    \shortstack{339--342 \\ 1,107--1,110 \\ 4,179--4,182} \\
    \bottomrule
  \end{tabular}
\end{table}

The current encoder uses a five-byte \texttt{IPIO} version header and four-byte
content lengths. With a six-byte vehicle identifier and the evaluated planning
fields, a request without an object is 68~B. Adding an object from 256~B to
4~KiB and a 7--10-B task identifier raises the profile-record fields to
83--86~B. These fields occupy
32.4--33.6\% of a 256-B object, 8.1--8.4\% of a 1-KiB object, and 2.0--2.1\% of
a 4-KiB object. Thus, the profile-record fraction decreases rapidly as content
grows and remains below 9\% at 1~KiB or larger. This percentage measures
profile overhead relative to object size. Complete wire cost also includes
the IPI envelope and the adapter and path framing. The path experiments report
complete serialized IPI-frame size on PC5 and application-object size within the
Uu record.

\subsection{Direct PC5 Frame-Size and Coverage Envelope}
\label{sec:results-pc5}

\begin{figure}[t]
  \centering
  \includegraphics[width=0.96\columnwidth]{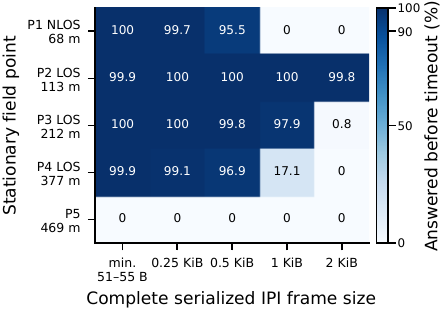}
  \caption{Stationary PC5 requests answered before timeout. Row labels identify
  the measured LOS or NLOS condition where recorded. Each cell is the percentage
  of issued requests receiving a sequence-matched response before timeout for
  the indicated field point and complete serialized IPI frame size.}
  \Description{A matrix reports the percentage of requests answered before
  timeout for the minimum IPI frame and complete frames from 0.25 to 2 KiB at
  five stationary points.}
  \label{fig:pc5-results}
\end{figure}

The PC5 experiment characterizes the joint complete-frame-size and coverage
envelope of the direct path. Figure~\ref{fig:pc5-results} reports the fraction
of requests answered before timeout for each complete IPI frame size at five
field points. P1 is building-obstructed and non-line-of-sight (NLOS) at 68~m. P2--P4
are line-of-sight (LOS) at 113, 212, and 377~m. P5 is 469~m from the RSU.

At the separate 7-m reference point, 999 of 1,000 0.25-KiB requests received a
response, and every 0.5--2-KiB request did. Their p50 RTT remained near 100~ms,
and p95 ranged from 106.694 to 111.663~ms.
Across LOS points P2--P4, the 2-KiB failure rate rose from 0.2\% to 99.2\% and
then to 100\%. The corresponding 1-KiB rate rose from 0\% to 2.1\% and 82.9\%.
No request at P5 received a response. At the shorter NLOS P1 point, no 1- or
2-KiB request received a response.

The moving-route runs further separate response completion from response RTT.
Across four runs with a 256-B complete IPI frame, 2,553 of
3,675 issued requests received a response, or 69.5\%. Individual runs ranged
from 59.1\% to 76.3\%, while p95 RTT among received responses ranged from 41.621
to 108.421~ms. The issued-request denominator counts missing responses as
failures; received-response RTT percentiles exclude them.

\emph{Observation 1:} The measured PC5 path exhibits a joint frame-size and
coverage envelope. At P2, every tested frame received a response in at least
99.8\% of attempts. At P3 and P4, larger frames lost availability before
compact frames. At P5, no tested frame received a response.

\subsection{5G Uplink Application-Object, Adapter, and Radio Envelope}
\label{sec:results-5g-payload}
\label{sec:results-protocol}
\label{sec:results-signal-tdd}

\begin{figure}[t]
  \centering
  \includegraphics[width=0.96\columnwidth]{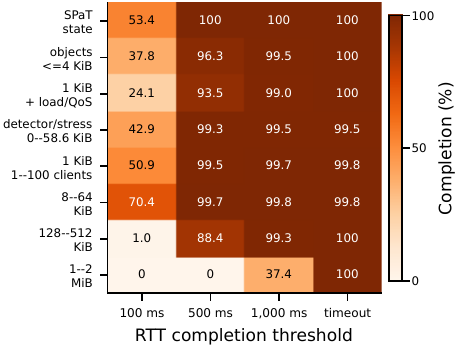}
  \caption{Uplink-heavy 5G completion. Cells report the percentage of all
  issued IPI requests completed within each RTT threshold; the final column
  reports completion before timeout. The load/QoS and
  detector requests also contribute to the applicable object-size rows.}
  \Description{A matrix reports issued-request completion within 100, 500, and
  1,000 milliseconds and before timeout for eight analysis rows.}
  \label{fig:5g-deadlines}
\end{figure}

The 5G uplink-heavy cycle sends the configured IPI application object from the
vehicle and receives a compact acknowledgment after d1 decodes it.
Figure~\ref{fig:5g-deadlines} groups 698,100 unique issued requests into eight
analysis rows. The load/QoS and detector requests appear both in their
condition-specific rows and in the applicable object-size rows. Consequently,
the displayed row denominators sum to 752,200, although the number of unique
requests remains 698,100. Each row uses its own denominator when reporting
completion against common RTT thresholds. The subsequent analyses organize
controlled comparisons by object size, adapter, field condition, direction,
and deployed configuration.

All 60,000 requests in the at-most-4-KiB view received responses, but only
37.76\% finished within 100~ms and 96.29\% within 500~ms. This view excludes the
separate $-120$-dBm fragmented-UDP repeat. In the 1-KiB load/QoS view, 24.12\%
and 93.47\% finished within the same thresholds. All 18,000 requests in
the 128--512-KiB view received responses; 0.99\% finished within 100~ms and
88.36\% within 500~ms. The 14,000 requests at or above 1~MiB also received
responses, yet none finished within 500~ms and 37.39\% finished within 1~s.
Their p95 reached 2.5--10.8~s, while a separate 256-KiB variable-path condition
reached 43.8~s. These rows combine field and workload conditions into an
overall envelope. The following
analyses vary one factor within each controlled comparison.

One workload family grounds the object-size sweep in V2X-Radar detections. The
source contains 922 serialized object lists with a 19.2-KiB
median, a 23.4-KiB 99th percentile, and a 24.4-KiB maximum. The experiments
also replay application objects from 8~KiB to 2~MiB and include a 58.6-KiB
stress object. These objects occupy the application-object field in IPI
operation records. Each response cycle measures the transmission of one
vehicle-originated CAV object and the return of its correlated acknowledgment.

\begin{figure}[t]
  \centering
  \includegraphics[width=0.96\columnwidth]{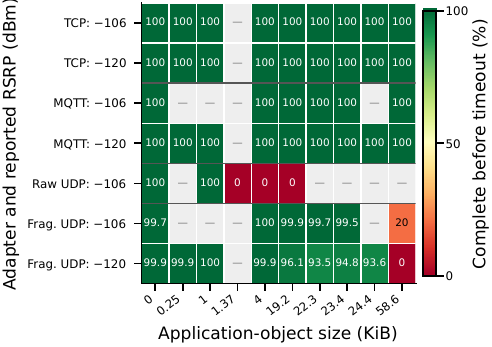}
  \caption{Uu requests returning a complete response before timeout, grouped by
  adapter, reported RSRP, and application-object size. Gray dashes mark
  unevaluated combinations; fragmented UDP requires complete reassembly.}
  \Description{A matrix reports the percentage of issued requests returning a
  complete response before timeout for each evaluated combination of adapter,
  application-object size, and reported RSRP.}
  \label{fig:protocol-results}
\end{figure}

The adapter comparison evaluates persistent TCP, persistent MQTT QoS~0, raw
UDP, and fragmented UDP. Figure~\ref{fig:protocol-results} compares the
evaluated application-object and reported RSRP combinations. TCP, MQTT, and
fragmented UDP were tested at both reported RSRP conditions, while raw UDP was
collected
at $-106$~dBm. Because MQTT runs over TCP and the two setups differ in socket
options, framing, and broker processing, this comparison characterizes complete
adapter implementations. It cannot isolate any one transport mechanism.

Every evaluated TCP and MQTT request received a response at both RSRP values.
However, the 58.6-KiB p95 exceeded 660~ms at $-120$~dBm. Every evaluated
TCP/MQTT condition through 19.2~KiB had p95 below 500~ms in both field
conditions, whereas the $-120$-dBm MQTT condition reached 539.780~ms at
22.3~KiB. Under the controlled one-UE, dedicated 40-MHz configuration,
approximately 20~KiB is therefore the largest evaluated application-object size
whose TCP and MQTT p95 remained below 500~ms in both reported field conditions.
Every 0- and 1-KiB raw-UDP request received a complete
response, but no larger tested raw
datagram did. Fragmentation sustained at least 93.5\% completion through
25~KiB. At 58.6~KiB, completion fell to 20\% at $-106$~dBm and 0\% at
$-120$~dBm.

The adapter comparison exposes distinct failure modes: raw and fragmented UDP
lose some or all complete responses for larger tested objects, whereas TCP and
MQTT retain responses but develop longer RTT tails. A response arriving
after the chosen RTT threshold and a missing response both count as misses.
This comparison captures the outcome for the application. In particular,
the raw-UDP result also depends on datagram sizing and the path's ability
to deliver a complete datagram.

\begin{figure}[t]
  \centering
  \includegraphics[width=0.96\columnwidth]{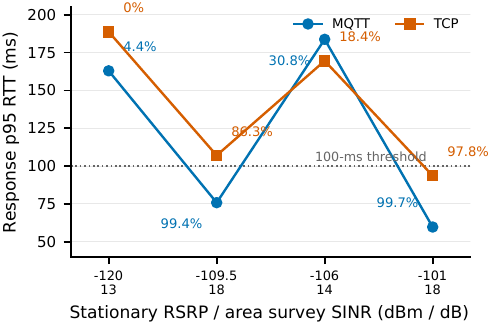}
  \caption{Detector-sized uplink-heavy responses across four stationary
  70/20/10 conditions. Lines give response p95 RTT; labels give the percentage
  of issued requests completed within 100~ms.}
  \Description{TCP and MQTT lines show response p95 round-trip time at four
  stationary RSRP and area-survey SINR conditions. Labels show the percentage
  of issued requests completed within 100 milliseconds.}
  \label{fig:signal-effects}
\end{figure}

To compare field conditions without changing the workload or adapter, the next
comparison holds both fixed across four stationary locations. The 1-KiB control
remains stable
within each adapter:
MQTT p95 spans 40.0--46.1~ms, and TCP spans 137.3--150.4~ms. Detector-sized
objects show a different pattern in Figure~\ref{fig:signal-effects}.

The four stationary conditions report RSRP of $-120$, $-109$ to $-110$,
$-106$, and $-101$~dBm, with area-survey SINR of 13, 18, 14, and 18~dB in the
same order. MQTT completion within 100~ms was 4.4\%, 99.4\%, 30.8\%, and
99.7\%; TCP reached 0\%, 86.3\%, 18.4\%, and 97.8\%. Their p95 RTTs followed
the same nonmonotonic pattern. The $-101$-dBm location produced the highest
100-ms completion and lowest p95 RTT for both adapters. However, the
$-106$-dBm condition had lower 100-ms completion and higher p95 RTT than the
pooled $-109$ to $-110$-dBm conditions despite its higher RSRP. Detector-sized
p95 RTT therefore does not vary monotonically with RSRP alone.

\subsection{Direction and TDD Configuration}
\label{sec:results-downlink}
\label{sec:results-tdd-direction}

The preceding experiments characterize vehicle-originated objects. A
downlink-heavy cycle next reverses the large-object direction. Under the
established 70/20/10 configuration, the
vehicle received all 2,000 TCP and all 2,000 MQTT objects. As returned size
increased from 1 to 500~KiB, p95 RTT rose from 45.8 to 93.4~ms for TCP and from
40.0 to 97.8~ms for MQTT. Maximum RTT reached 162.8 and 155.7~ms,
respectively.

\begin{figure}[t]
  \centering
  \includegraphics[width=0.96\columnwidth]{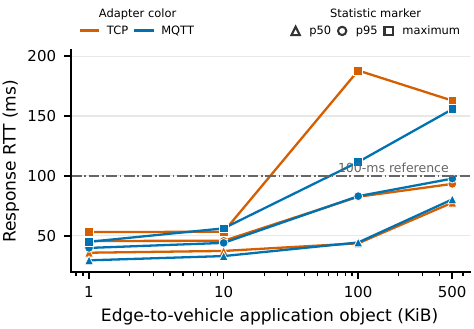}
  \caption{Downlink-heavy response RTT under 70/20/10. The vehicle issues a
  compact request and validates each complete 1--500-KiB returned object. Each
  marker summarizes 500 exchanges.}
  \Description{TCP and MQTT median, 95th-percentile, and maximum response
  round-trip times are plotted for edge-to-vehicle objects from 1 to 500
  kibibytes.}
  \label{fig:downlink-latency}
\end{figure}

The direction reversal changes the large-object boundary. At 500~KiB, the
downlink p95 values remain below the 100-ms reference, although their maxima
cross it. Under the same profile and gateway, the corresponding uplink-heavy
500-KiB p95 values are 258.2~ms for TCP and 267.3~ms for MQTT.

\emph{Observation 2:} Under 70/20/10, the 500-KiB returned-object p95 remains
below 100~ms, while the same-size vehicle-originated p95 exceeds 250~ms for both
adapters. Application developers can use this difference to choose what
data to send and which processing to offload to infrastructure.

\begin{figure*}[t]
  \centering
  \includegraphics[width=0.90\textwidth]{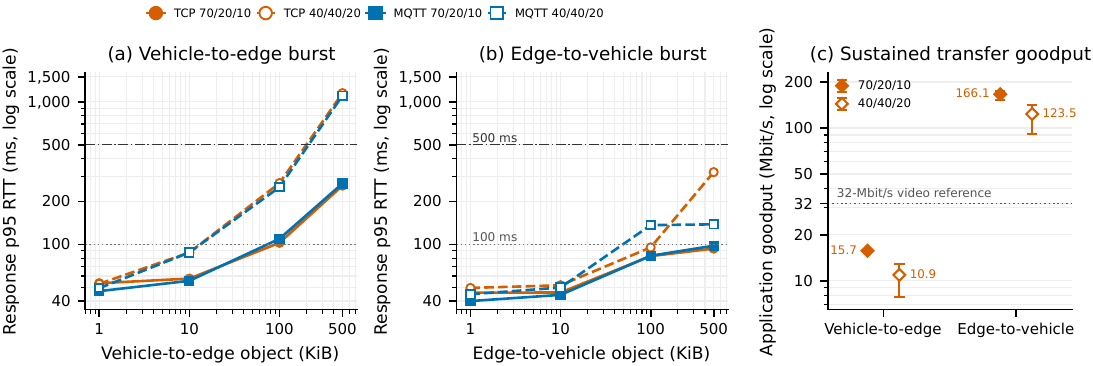}
  \caption{Same-device comparison of two deployed TDD configurations. Panels
  (a--b) report TCP and MQTT p95 RTT for 1--500-KiB objects; each symbol
  summarizes 500 validated exchanges. Panel (c) reports three exact 50-MiB
  transfers per profile and direction; diamonds show means and whiskers span
  the three transfers. Filled and hollow symbols denote 70/20/10 and 40/40/20.}
  \Description{Three panels compare two TDD profiles using one GL-X3000:
  uplink-heavy p95 RTT, downlink-heavy p95 RTT, and directional goodput.}
  \label{fig:tdd-profiles}
\end{figure*}

This directional asymmetry raises a configuration question: does the ordering
persist when the deployed TDD configuration changes?
Figure~\ref{fig:tdd-profiles} compares the full bidirectional matrix using one
GL-X3000 at one stationary location under both profiles.

Network engineers had tuned the accompanying radio and network settings for
the default 70/20/10 deployment. Starting from that baseline, we tested
70/20/10, 40/40/20, and 70/20/10 in sequence. Across the repeated 70/20/10
controls, TCP p95 differed by only
0.22--1.29\% for 1--100~KiB objects. The matched profile blocks used one
GL-X3000 at nearly identical positions, with median RSRP of $-99$ and
$-98$~dBm and median SINR of 20~dB. Cell~2 served every block without handoff
while Cell~1 was locked out.

All 8,000 requests received responses under each profile. For 500-KiB
vehicle-to-edge objects,
TCP p95 rose from 258.200~ms under 70/20/10 to 1,149.368~ms under 40/40/20.
MQTT p95 rose from 267.336 to 1,104.331~ms. Across all sizes and adapters,
40/40/20 also produced higher edge-to-vehicle p95 values. The fraction exceeding
100~ms rose from 14.54\% to 30.85\%, and the fraction exceeding 500~ms rose from
0.04\% to 9.81\%. The profiles are nearly tied at 1~KiB, but their tails diverge
as object size increases. Thus, the deployed 40/40/20 configuration produced
higher p95 RTTs for larger objects despite doubling the nominal fixed uplink
share from 20\% to 40\%. A test restricted to 1-KiB uplink exchanges would
have missed the large-object penalty.

Restricting the analysis to common RSRP/SINR preserved the ordering in 15 of 16
p95 comparisons. A separate endpoint control measured d1 processing for the
500-KiB TCP uplink at 1.617--1.619~ms p50. This processing time is too small to
explain the end-to-end difference between the two deployed configurations.
The measurements compare the complete deployed configurations. The internal
cause remains unresolved because the comparison does not isolate nominal
slot allocation from scheduler, gateway, or other implementation behavior.

The same ordering appears in sustained 50-MiB transfers. Vehicle-to-edge
goodput averaged 15.691 and 10.913~Mbit/s under 70/20/10 and 40/40/20, a 30.4\%
reduction. Edge-to-vehicle goodput averaged 166.106 and 123.451~Mbit/s, a 25.7\%
reduction. Every matched transfer under 40/40/20 was slower. Together with the
burst results, these transfers show no consistent RTT improvement and lower
sustained goodput under the deployed 40/40/20 configuration.

The two vehicle-to-edge means equal 49.0\% and 34.1\% of the 32-Mbit/s
vehicle-video requirement in Table~\ref{tab:application-envelopes}. The
edge-to-vehicle means exceed their corresponding vehicle-to-edge means by more
than tenfold. Application support therefore depends on the required direction,
not a bidirectional peak.

Under 70/20/10, GL-X3000 upload and download goodput exceed the closest MG52
controls by 30.8\% and 31.0\%, and the severe MG52 large-uplink condition does
not recur. Because device and session differ, only the GL-X3000 profile blocks
support the TDD comparison.

\subsection{Concurrent Bursts, Streams, and Recovery}
\label{sec:results-mixed}

\begin{figure}[t]
  \centering
  \includegraphics[width=0.87\columnwidth]{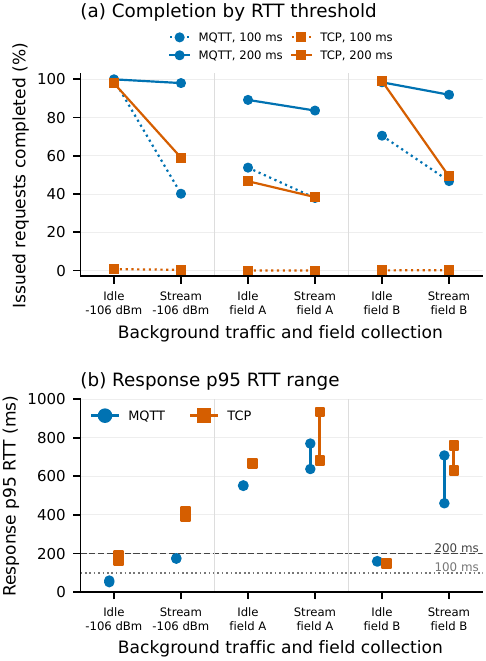}
  \caption{A 1-KiB foreground application-object exchange at idle and during a
  sustained uplink stream. Panel (a) reports completion within 100 and 200~ms;
  panel (b) reports the response p95 RTT range. Lines connect only paired
  conditions from one field collection.}
  \Description{Two panels compare completion and response p95 RTT for a
  1-kibibyte foreground application-object exchange with and without a
  sustained uplink stream across three field collections.}
  \label{fig:mixed-results}
\end{figure}

The preceding experiments measure one foreground cycle or sustained transfer at
a time. Remote operation instead combines sustained vehicle video and control
with event-triggered fault or planning bursts. Figure~\ref{fig:mixed-results}
places a compact 1-KiB foreground exchange beside a continuing uplink stream on
the same host and UE.

At $-106$~dBm, one background stream with a 25-Mbit/s offered target reduced MQTT
$C_{\mathrm{RTT}}(100\,\mathrm{ms})$ from 99.70\% to 40.15\% and TCP
$C_{\mathrm{RTT}}(200\,\mathrm{ms})$ from 97.90\% to 59.00\%. MQTT p95
increased from 52--60 to 174--176~ms, while TCP increased from 162--194 to
388--420~ms. Achieved background traffic was 1.320--5.743~Mbit/s, below the
32-Mbit/s remote-video reference.

The foreground tail does not increase monotonically with achieved background
rate, but every paired active-stream condition increases it on the shared host,
UE, and radio path.
Even below the 32-Mbit/s video reference, the continuing stream reduces the
fraction of foreground cycles completed within the selected threshold.
Infrastructure operators should therefore test the timing of short service
exchanges while uploads are active.

A separate QoS-label probe requests a 5G Quality of Service Identifier (5QI)
but observes an Internet Protocol Type of Service (TOS) field of
\texttt{0x0}. The requested label therefore does not produce a nonzero IP
marking.

\begin{figure*}[t]
  \centering
  \includegraphics[width=0.78\textwidth]{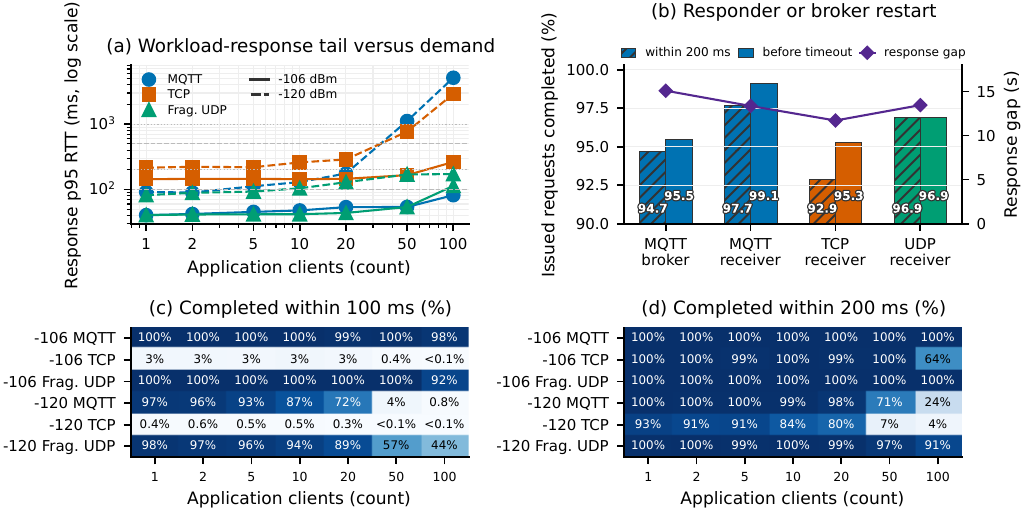}
  \caption{Demand and interruption for 1-KiB workloads. Panels (a), (c), and (d) report
  p95 RTT and completion within 100 and 200~ms as logical clients increase behind
  one UE. Panel (b) reports completion and response gaps after a 10-s endpoint
  or broker restart.}
  \Description{Four panels compare p95 RTT and RTT-threshold completion as
  application clients increase, plus completion and response gaps during
  endpoint restarts.}
  \label{fig:concurrency-interruption}
\end{figure*}

The paired stream experiment compares one foreground cycle with and without one
continuing stream. The client and interruption experiments separate two
additional conditions: simultaneous application demand and endpoint loss
(Figure~\ref{fig:concurrency-interruption}).

The 1--100 logical clients share one physical UE and its fixed network
connection. The sweep therefore increases simultaneous application demand
without adding UEs. Because each client waits for its response or timeout
before sending again, a longer wait reduces its realized request rate.
Fleet contention and independent periodic or event-triggered arrivals
require a different workload.

At 100 clients and $-106$~dBm, p95 RTT was 81.850~ms for
MQTT, 264.070~ms for TCP, and 113.391~ms for fragmented UDP. In the
$-120$-dBm run, p95 reached 5.136~s for MQTT and 2.908~s for TCP. Fragmented UDP
p95 was 172.500~ms, but 9,189 of 100,000 cycles received no response. At the
same $-120$-dBm condition, MQTT
completion within 100~ms fell from 96.6\% with one client to 0.751\% with 100
clients.

Endpoint-restart trials expose a different failure mode. The 10-s trials
targeted the MQTT broker, MQTT receiver, TCP receiver, and UDP receiver. Their
200-ms completion rates were 94.7\%, 97.7\%, 92.9\%, and 96.9\%. The four
response gaps ranged from 11.715 to 15.101~s. The client sweep shows that
concurrent demand widens RTT tails while responses continue. In contrast, the
restart trials create longer intervals without responses. Response-only
percentiles exclude the latter intervals, but issued-request completion retains
them.

\subsection{Application-Threshold Comparison}
\label{sec:results-cross-application}

\begin{figure}[t]
  \centering
  \includegraphics[width=0.80\columnwidth]{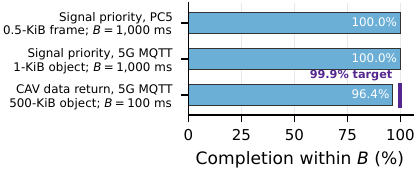}
  \caption{Completion within published deadlines. PC5 uses 0.5~KiB at 7~m
  ($n=1{,}000$); 5G MQTT/70/20/10 uses 1~KiB ($n=1{,}000$) and a 500-KiB
  return ($n=500$). Purple marks the 99.9\% return target.}
  \Description{A horizontal bar chart compares three measured request/result
  cycles with their published deadlines. A purple line marks the completion
  target reported for the data-return cycle.}
  \label{fig:cross-application}
\end{figure}

Having established the path and coexistence boundaries, we compare three
complete cycles with published deadlines in Figure~\ref{fig:cross-application}.
Only the source for the CAV data-return exchange specifies a
completion-percentage target.

Both emergency-vehicle signal-priority probes completed all 1,000 cycles within
1~s. By contrast, the 500-KiB MQTT return completed 96.4\% of 500 cycles within
100~ms, below its 99.9\% target. These are observed completion fractions for
communication cycles. The trial counts cannot establish the very high
reliability specified for some applications in
Table~\ref{tab:application-envelopes}.

\subsection{Summary and Insights}
\label{sec:results-insights}

\emph{Observation 3:} Direction, deployed TDD configuration, continuing traffic,
and concurrent demand each move fixed-size operations across selected RTT
thresholds. MQTT 100-ms completion ranges from 4.4\% at $-120$~dBm to 99.7\%
at $-101$~dBm. The same-device TDD comparison raises the percentage of
operations above 500~ms from 0.04\% to 9.81\%, while a continuing uplink stream
reduces 1-KiB MQTT completion within 100~ms from 99.7\% to 40.15\%.

Together, Observations~1--3 yield three design insights:

\begin{itemize}
  \setlength{\itemsep}{1pt}
  \setlength{\parskip}{0pt}
  \setlength{\parsep}{0pt}
  \item \emph{Insight 1:} \textbf{The measured direct V2X path has a limited
  payload and coverage envelope.} The IPI-to-SPaT bridge delivered all ten
  standard SPaT messages through the vendor callback. Separate IPI Cooperative
  Service sweeps showed that larger frames lost availability before compact
  frames at P3 and P4; P5 returned no response at any size. RSU
  placement and supplemental paths must account for both application frame size
  and route coverage.

  \item \emph{Insight 2:} \textbf{CAV developers must account for application
  object size, transfer direction, radio conditions, and network load when
  designing safety-critical applications.} On the one-UE 5G path,
  approximately 20~KiB is the largest
  TCP/MQTT size with p95 below 500~ms in both field conditions. At 500~KiB,
  returned-object p95 is below 100~ms, while vehicle-originated p95 exceeds
  250~ms.

  \item \emph{Insight 3:} \textbf{Future radios and networks for CAVs must
  support bursts and streams in both directions within application deadlines.}
  \par\noindent Deployed 40/40/20 had twice the nominal fixed
  uplink share yet produced higher large-object p95 RTT and lower goodput than
  70/20/10; continuing traffic and concurrent demand also moved operations
  across RTT thresholds. Radio and network providers should test large
  uploads, returned objects, and mixed traffic explicitly when evaluating
  configurations for CAV use.
\end{itemize}

\section{Future Research Directions}
\label{sec:future-directions}

Applications should expose object size, direction, deadline, freshness, traffic
pattern, and completion requirements to networks. Networks should report
whether they can admit and sustain each service
\cite{ngmn2021tdd,itu2023m2160}.

These contracts should guide deadline-aware admission and directional
scheduling for compact messages, bursts, and streams. Communication systems
should also preserve operation state or terminate a service in time for local
fallback after disruption. Benchmarks should exercise both paths under
mobility, multiple UEs, traffic, and restart, and report deadline completion,
directional goodput, fairness, recovery, and timeouts.

\section{Conclusion}
\label{sec:conclusion}

Using IPI as a common contract, this real-vehicle study identifies communication
boundaries for CV/ITS messages and CAV operations over PC5 and 5G Uu.

On PC5, the IPI-to-SPaT bridge delivered standard J2735 messages, and IPI
Cooperative Service sweeps exposed a limited payload and coverage envelope. On
Uu, object size, direction, radio condition, continuing traffic, and concurrent
demand affect completion within the measured RTT thresholds. The contrast
between large uploads and returned objects guides decisions about data volume
and offloading. The stream experiment shows why infrastructure operators
should test short exchanges alongside continuing uploads. The configuration
comparison shows why radio and network providers should test large objects in
both directions alongside compact messages. Future radios and networks for
CAVs must support bursts and streams in both directions within application
deadlines.

\section*{Use of AI-assisted editing}
OpenAI Codex assisted with revising the preprint text in response to peer
review. The revisions draw on the existing experimental records.

\clearpage
\bibliographystyle{ACM-Reference-Format}
\bibliography{references}

\clearpage
\raggedbottom
\appendix
\numberwithin{figure}{section}
\numberwithin{table}{section}
\section{IPI Serialization and Lifecycle}
\label{app:ipi-contract}

The Intersection Programming Interface (IPI) separates application meaning
from path-specific serialization. The message profile carries one independent
SAE International J2735 message. The operation profile
carries the state and outcome of a continuing connected and automated vehicle
(CAV) operation. The Uu and PC5 bindings preserve the same operation fields,
although their byte encodings and size limits differ. Table~\ref{tab:ipi-wire-layout}
states the current Uu field order; Section~\ref{app:capability-deployment}
describes the corresponding PC5 binding.
All multibyte integers and 64-bit floating-point values in the byte-oriented
records use big-endian order. A \texttt{string16} uses a two-byte unsigned
length, while a \texttt{section32} uses a four-byte unsigned length.

\begin{table}[H]
  \caption{Current IPI Uu record order and profile fields. Bracketed fields are
  present only when selected by the preceding flag byte.}
  \label{tab:ipi-wire-layout}
  \centering
  \scriptsize
  \setlength{\tabcolsep}{2.2pt}
  \renewcommand{\arraystretch}{1.03}
  \begin{tabular}{@{}p{0.25\columnwidth}p{0.68\columnwidth}@{}}
    \toprule
    Record & Fields in serialized order \\
    \midrule
    Uu session envelope & \texttt{magic:"IPIS":4}; \texttt{version:u8}; \texttt{recordKind:u8}; \texttt{topic:string16}; \texttt{messageId:string16}; \texttt{sentAtUnixNs:i64}; \texttt{intersectionId:string16}; \texttt{transport:u8}; \texttt{sourceType:u8}; \texttt{sourceId:string16}; \texttt{metadataFlags:u8}; [\texttt{sessionId:string16}]; [\texttt{correlationId:string16}]; [\texttt{priority:string16}]; [\texttt{sequence:u64}]; [\texttt{expiresAtUnixNs:i64}]; \texttt{payloadType:string16}; \texttt{payloadLength:u32}; \texttt{profileRecord:payloadLength} \\
    J2735 message profile & \texttt{messageType:u8}; \texttt{payloadLength:u32}; complete pre-encoded J2735 bytes \texttt{payload:P}. The profile record is $P+5$~B. \\
    Uu operation prefix & \texttt{magic:"IPIO":4}; \texttt{version:u8}; \texttt{sessionId:16}; \texttt{vehicleIdLength:u8}; \texttt{vehicleId:N}; \texttt{serviceClass:u8}; \texttt{guidanceStatus:u8}; \texttt{contentFlags:u8} \\
    Optional scalars & [\texttt{requestedHorizonMs:u16}]; [\texttt{confidence:u8}]; [\texttt{expirationTimeDs:u32}] \\
    Optional content & [\texttt{planning:section32}]; [\texttt{perception:section32}]; [\texttt{control:section32}]; [\texttt{object:section32}]; [\texttt{taskId:section32}] \\
    Planning content & \texttt{fallbackRoute:u8}; \texttt{waypointCount:u16}; per waypoint: latitude/longitude \texttt{:f64}, elevation-present \texttt{:u8} and optional \texttt{f64}, speed-present \texttt{:u8} and optional \texttt{f64}, dwell-present \texttt{:u8} and optional \texttt{u16} \\
    Perception content & \texttt{objectCount:u16}; per object: \texttt{id:4}, \texttt{class:u8}, latitude/longitude \texttt{:f64}, optional elevation and velocity with one-byte presence fields, then \texttt{covarianceLength:u8} and covariance bytes \\
    Control content & \texttt{commandCount:u16}; per command: \texttt{axis:u8} and two-byte permille value encoded after adding 32,768 \\
    \bottomrule
  \end{tabular}
\end{table}

The Uu session-envelope metadata flags assign \texttt{0x01}, \texttt{0x02},
\texttt{0x04}, \texttt{0x08}, and \texttt{0x10} to session, correlation,
priority, sequence, and expiration. The operation-content flags assign these
same bit values to horizon, confidence, expiration, planning, and perception;
\texttt{0x20}, \texttt{0x40}, and \texttt{0x80} select control, application
object, and task identifier. The ordered records make message identity,
operation correlation, source, send time, intersection, communication path,
session, role, and content independently decodable.

The two serialized fields named \texttt{sessionId} serve different namespaces.
The optional textual value in the IPIS envelope identifies the transport
session and lease and must match a session-bearing IPIS topic. The mandatory
16-B value in the IPIO operation record groups application operations and is
also retained by the PC5 profile. When IPIS carries an operation, both values
occur in the same service invocation, but no bytewise equality or conversion is
defined between them. A non-session binding may therefore omit the envelope
value while retaining the operation value.

The \texttt{recordKind} values 1--9 denote registration, heartbeat, patch,
termination, service request, service update, event, telemetry, and passenger
connected-vehicle response. Transport values 0--5 denote roadside-unit V2X,
C-V2X, 5G, wired backhaul, Bluetooth Low Energy, and HTTP backhaul. Source
values 0--5 denote a passenger connected vehicle, CAV, pedestrian device,
cloud service, intersection, and infrastructure. The \texttt{messageId}
identifies one envelope, while \texttt{correlationId} identifies the request
to which an update or result belongs. Thus, \texttt{recordKind}, operation
status, and correlation identify the record's role without interpreting its
application object.

The one-byte enumerations are fixed as follows. Service class maps 0, 1, and 2
to guided planning, guided perception, and guided control. Guidance status maps
0--3 to request, update, complete, and reject. Object class maps 0--3 to
vehicle, pedestrian, cyclist, and obstacle. Control axis maps 0--2 to steering,
throttle, and brake. \texttt{fallbackRoute} is Boolean, where 0 retains the
primary route and 1 selects the fallback route. A terminal fallback result maps
0--3 to not attempted, activated, succeeded, and failed. The
\texttt{service-response-v1} body, rather than the IPIO operation record,
serializes this result. The suffix begins with \texttt{failureCode:u8}. The next
field is \texttt{fallbackPresent:u8}, followed by optional
\texttt{fallbackResult:u8}. The final field is \texttt{detail:string16}.

The optional \texttt{expirationTimeDs} is an unsigned decisecond count. The
wire record does not encode an epoch; therefore, endpoints that use this field
must provision the same reference origin and pass time in that clock domain to
the freshness check. The field is absent from the measurement workloads. Those
workloads instead use binding-level expiration and a local monotonic timeout to
determine whether a response is accepted.

Every operation requires a 16-B session identifier, a 1--16-B vehicle
identifier, a service class, a guidance status, and the content flag byte.
Horizon, confidence, expiration, typed content, application object, and task
identifier are optional. Typed content must match the service class, and a
rejected operation cannot carry planning, perception, or control guidance. The
implementation also enforces a horizon of at most 60~s, confidence from 0 to
100, 1--50 planning waypoints, at most 64 detected objects, and 1--10 control
commands. The four-byte Uu application-object length supports the
128-KiB--2-MiB objects evaluated without application-level chunking. The
implementation accepts a Uu operation section through the unsigned 32-bit wire
bound. The private-5G measurement receiver applies a separate 16-MiB packet
safety limit. In contrast, the J2735 PC5 profile bounds its object field at
2,048~B, and the installed vendor interface limits the complete submitted
application packet to 4,080~B.

Table~3 of the main manuscript reports the current Uu operation profile record
before its common envelope or adapter-specific framing. With the evaluated
fields, a request without an object
is 68~B, while an object of $O$ bytes and a 7--10-B task identifier produce
$O+83$ to $O+86$~B. Retained pre-header IPI artifacts carry the same fields:
the May large-object records use four-byte sections and add 78--81~B, whereas
the July load/QoS and detector records use two-byte sections and add 70--75~B.
The decoder accepts both forms; the encoder emits only the versioned form in
Table~\ref{tab:ipi-wire-layout}.

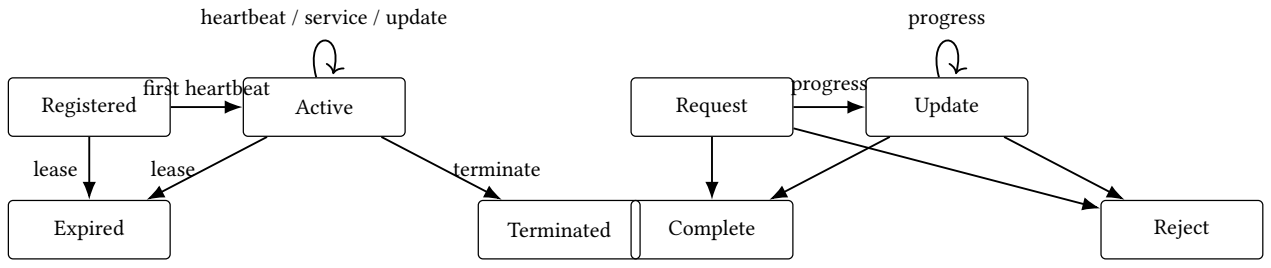
\begin{figure}[H]
  \centering
  \resizebox{0.98\columnwidth}{!}{%
  \begin{tikzpicture}[
    node distance=7mm and 8mm,
    state/.style={draw,rounded corners=1.5pt,minimum width=18mm,minimum height=6.5mm,align=center,font=\scriptsize},
    flow/.style={-{Latex[length=2mm]},semithick},
    note/.style={font=\scriptsize,align=center}
  ]
    \node[state] (reg) {Registered};
    \node[state,right=of reg] (active) {Active};
    \node[state,below left=of active] (expired) {Expired};
    \node[state,below right=of active] (terminated) {Terminated};
    \draw[flow] (reg) -- node[above,note]{first heartbeat} (active);
    \draw[flow] (active) edge[loop above] node[above,note]{heartbeat / service / update} (active);
    \draw[flow] (reg) -- node[left,note]{lease} (expired);
    \draw[flow] (active) -- node[left,note]{lease} (expired);
    \draw[flow] (active) -- node[right,note]{terminate} (terminated);

    \node[state,right=25mm of active] (request) {Request};
    \node[state,right=of request] (update) {Update};
    \node[state,below left=of update] (complete) {Complete};
    \node[state,below right=of update] (reject) {Reject};
    \draw[flow] (request) -- node[above,note]{progress} (update);
    \draw[flow] (update) edge[loop above] node[above,note]{progress} (update);
    \draw[flow] (request) -- (complete);
    \draw[flow] (update) -- (complete);
    \draw[flow] (request) -- (reject);
    \draw[flow] (update) -- (reject);
  \end{tikzpicture}}
  \caption{Implemented session lifecycle (left) and correlated operation
  lifecycle (right). Expired and terminated sessions and completed or rejected
  operations are terminal.}
  \Description{Two state diagrams show session registration, activation,
  expiration, and termination and operation request, update, completion, and
  rejection transitions.}
  \label{fig:ipi-lifecycle}
\end{figure}

Figure~\ref{fig:ipi-lifecycle} shows the two state machines enforced above the
wire encoding. Registration creates a leased session. Its first valid
heartbeat activates the session, and later heartbeats renew the monotonic
lease. An active session accepts authorized operations and telemetry until it
is terminated or the lease expires. Within an operation, one request may
produce zero or more correlated updates followed by exactly one completion or
rejection. Duplicate identities, correlation mismatches, and second terminal
responses are rejected.

All 18 registered test programs pass. Contract-level tests cover profile
serialization, current and retained encodings, malformed input, duplication,
freshness, correlation, expiration, and terminal state. Path and runtime tests
cover the PC5 and Uu adapters, session and broker exchange, detector objects,
policy and offload logic, and task dispatch. Together, these tests establish
that IPI preserves its lifecycle and correlation invariants across both
bindings. The selected binding supplies path delivery, retransmission,
congestion control, scheduling, admission, and security.

\section{Capability and Deployment Boundaries}
\label{app:capability-deployment}

Table~\ref{tab:ipi-capability} positions IPI's application-contract boundary
relative to adjacent standards, platforms, and middleware. J2735 defines
interoperable vehicle-to-everything (V2X) messages. The Third Generation
Partnership Project (3GPP) V2X Application Enabler (VAE) and European
Telecommunications Standards Institute (ETSI) Multi-access Edge Computing
(MEC) specifications expose network and edge procedures. Deployment platforms
and CAV middleware add transactions for selected applications. IPI retains
J2735 content and supplies one correlated-operation contract across both
evaluated communication paths.

\begin{table*}[t]
  \centering
  \caption{Application-contract capabilities of IPI and adjacent standards or platforms.}
  \label{tab:ipi-capability}
  \scriptsize
  \setlength{\tabcolsep}{2.7pt}
  \renewcommand{\arraystretch}{1.04}
  \begin{tabular}{@{}p{0.15\textwidth}p{0.18\textwidth}p{0.20\textwidth}p{0.20\textwidth}p{0.18\textwidth}@{}}
    \toprule
    System category & J2735 content & Correlated operation state & Completion, rejection, and expiration & PC5 and Uu application bindings \\
    \midrule
    SAE J2735~\cite{saej2735_2020,saej2735_2024} & Defines interoperable V2X message formats & Outside the message dictionary & Outside the message dictionary & Transport integration remains external \\
    V2X Hub and CARMA~\cite{usdotv2xhub,usdotcarma} & Selected messages and plugins & Application- or plugin-specific transactions & Application- or plugin-specific handling & Deployment-specific integrations \\
    3GPP VAE and ETSI MEC~\cite{etsi123286r18,etsimec030} & Content supplied to service procedures & Service, session, publication, and subscription procedures & Procedure- or interface-specific lifecycle & Network and service exposure; application object remains external \\
    CAV middleware~\cite{asabe2024autowarev2x,gog2022d3,wu2024tentacles} & Target-specific features, trajectories, or control state & State defined for one application & Target-specific late-result and fallback behavior & Paths selected for that application \\
    IPI & Typed or byte-preserved J2735 content & Generic session, correlation, request, update, and result identity & Explicit completion, rejection, expiration, and terminal-state validation & Implemented serialized IPI bindings for PC5 and Uu \\
    \bottomrule
  \end{tabular}
\end{table*}

The PC5 path uses a Mocar on-board unit (OBU), a HUALI roadside unit (RSU), the
vendor's 2020 J2735 stack, custom packet type \texttt{0x1b}, and a 4,080-B
installed-interface limit. Each transmission carries one complete J2735
regional IPI Cooperative Service frame. The Uu path uses a dedicated Airspan AirSpeed
2900 fifth-generation (5G) New Radio (NR) n48 deployment with a 40-MHz channel,
one physical experiment user equipment (UE), and no ambient user traffic. The
vehicle gateway reaches the on-site MX250 and the directly connected d1 host
through the private packet core. Timed endpoint work is limited to required
frame parsing and returned-object validation. The probes do not quantify the
additional costs of application-layer authentication or message verification.

\begin{table}[H]
  \caption{Controls retained across the two measured paths.}
  \label{tab:deployment-controls}
  \centering
  \scriptsize
  \setlength{\tabcolsep}{2.2pt}
  \renewcommand{\arraystretch}{1.03}
  \begin{tabular}{@{}p{0.25\columnwidth}p{0.68\columnwidth}@{}}
    \toprule
    Dimension & Retained condition \\
    \midrule
    PC5 observation & Sender-monotonic round-trip time (RTT), sequence-matched response, complete configured frame size, and Global Navigation Satellite System (GNSS) position \\
    PC5 radio export & The commercial devices did not export received power, channel, resource-pool, modulation, hybrid automatic repeat request, or retransmission records \\
    Uu occupancy & Dedicated 40-MHz n48 channel; one physical UE; no ambient users or traffic; experimental load introduced behind the same attachment \\
    Cell state & Cell~1 locked and not broadcasting; Cell~2 serving throughout; no handoff. Enabling both cells in earlier controls did not change the Cell~2 path or measured performance. \\
    Timing and validation & Unsynchronized endpoints; sender-monotonic RTT; every issued request retained in completion denominators; exact returned objects and bulk transfers checked by length, sequence, and a 32-bit cyclic redundancy check (CRC32) \\
    \bottomrule
  \end{tabular}
\end{table}

The stationary PC5 sweep used complete 256-, 512-, 1,024-, and 2,048-B IPI
frames. A separate minimum-frame control retained the 51--55-B identity and
timing header. Each planned phase issued 1,000 requests, waited 100~ms after
each response or timeout, and used a 1,000-ms response timeout. The OBU stack
was restarted between frame-size phases. Both request and completion were
padded to the configured nonzero frame size, and the completion copied the
request origin, sequence, initial send time, and configured length.

The moving-route experiment used complete 256-B IPI requests at a 200-ms
post-response interval. Runs R1 and R2 used a 1,000-ms timeout; R3 and R4 used
500~ms. Their issued counts were 675, 1,000, 1,000, and 1,000. The first run
ended after an operator stop; its 675 issued requests form its denominator.
All unanswered requests remain timeouts. Consequently, the reported percentage
answered before timeout is the fraction of issued IPI requests that received
the matching completion before the configured timeout. RTT percentiles describe
only those matched completions.

The 5G radio survey was a continuous three-drive collection with a Samsung 22
and G-NetTrack Pro rather than measurements at fixed application locations.
Its route-wide Reference Signal Received Power (RSRP) spanned $-121$ to
$-88$~dBm. Its Signal-to-Interference-plus-Noise Ratio (SINR) spanned $-20$ to
30~dB. Stationary application comparisons use the radio record retained by
their own campaign; nearby drive samples provide only area-level signal
context. The same-location GL-X3000 time-division duplex (TDD) comparison
recorded median RSRP of $-99$ and $-98$~dBm and median SINR of 20~dB under
70/20/10 and 40/40/20.

\section{Private-5G Workload Provenance}
\label{app:uu-provenance}

The workloads include Signal Phase and Timing (SPaT) messages, larger
application objects, offered load and Quality of Service (QoS) labels, and
logical clients. They use the Transmission Control Protocol (TCP), Message
Queuing Telemetry Transport (MQTT), or fragmented User Datagram Protocol
(UDP). Table~\ref{tab:uu-provenance} records the construction of every row in
the uplink-heavy completion envelope. Each row answers one workload question,
and each contributing condition is weighted by its issued requests rather than
first averaging adapters or field conditions. The size rows group requests by
object size. The load/QoS and detector rows evaluate two additional stress
questions using cycles that also enter the corresponding size rows. Therefore,
the eight row denominators total 752,200 request instances drawn from 698,100
unique issued requests. Each cell uses only the denominator of its displayed
row.

\begin{table*}[t]
  \centering
  \caption{Provenance of the uplink-heavy Uu completion-envelope rows. All pacing intervals follow a response or timeout.}
  \label{tab:uu-provenance}
  \fontsize{6.25}{7.15}\selectfont
  \setlength{\tabcolsep}{1.8pt}
  \renewcommand{\arraystretch}{1.04}
  \begin{tabular}{@{}p{0.115\textwidth}r p{0.095\textwidth}p{0.105\textwidth}p{0.070\textwidth}p{0.080\textwidth}p{0.185\textwidth}p{0.210\textwidth}@{}}
    \toprule
    Family & Issued & Object sizes & Adapters & Pacing & Timeout & Repetition or duration & Field and TDD context \\
    \midrule
    SPaT state & 2,000 & Compact SPaT & TCP, MQTT & 200~ms & 5~s & One 1,000-cycle block per adapter & Stationary May~13 baseline; 70/20/10 \\
    Objects $\leq$4~KiB & 60,000 & 0--4~KiB & TCP, MQTT, fragmented UDP & 200~ms & 3--60~s & Mostly 1,000 cycles per adapter/size & May baselines plus July~1 load/QoS and July~2 detector conditions; excludes the later $-120$-dBm repeat; 70/20/10 \\
    1-KiB load/QoS & 34,000 & 1~KiB & TCP, MQTT & 200~ms & TCP 5~s; MQTT 60~s & 1,000 cycles/condition; two one-stream repeats, then one block per 1/2/4-stream, label, and $-120$-dBm condition & Stationary $-106$- and $-120$-dBm locations; offered uplink streams; 70/20/10 \\
    Detector and stress objects & 20,100 & 0--58.6~KiB & TCP, MQTT, fragmented UDP & 200~ms & TCP 5~s; MQTT 60~s; UDP 3--8~s & Mostly 1,000 cycles/adapter/size; 100 cycles at 58.6-KiB fragmented UDP & Stationary detector-derived replay; 70/20/10 \\
    1--100 logical clients & 564,000 & 1~KiB & TCP, MQTT, fragmented UDP & 200~ms/client & TCP, frag. UDP: 5~s; MQTT: 30~s & One block/adapter/client level; 1,000 cycles per client at 1/2/5/10/20/50/100 clients & One physical UE and attachment; stationary; 70/20/10 \\
    8--64-KiB objects & 40,100 & 8--64~KiB & TCP, MQTT, fragmented UDP & 200~ms & 5--60~s & Mostly 1,000 cycles/adapter/size; 100-cycle upper stress control & Baseline and detector-derived field campaigns; 70/20/10 \\
    128--512-KiB objects & 18,000 & 128, 256, 512~KiB & TCP, MQTT & 200~ms & TCP 5~s; MQTT 30--60~s & One 1,000-cycle block/adapter/size in each contributing baseline campaign & Three stationary baseline field campaigns; 70/20/10 \\
    1--2-MiB objects & 14,000 & 1--2~MiB & TCP, MQTT & 200~ms & TCP 5~s; MQTT 30--60~s & 1,000 cycles per retained adapter/size block & Stationary baseline and large-object campaigns; 70/20/10 \\
    \bottomrule
  \end{tabular}
\end{table*}

Each logical client is closed-loop: it waits for a response or timeout, then
waits 200~ms before issuing its next request. With negligible RTT, its maximum
nominal rate is five requests/s; its realized rate is
$1/(\mathrm{RTT}+0.2~\mathrm{s})$. The 1--100 client levels share one physical
UE and one radio-network connection. They create application demand behind
that UE rather than contention among 100 independently scheduled UEs.

The continuing-load collections place one to four TCP streams beside the
1-KiB foreground cycles. Each stream offered 25~Mbit/s for 230~s, while its
receiver remained active for 260~s. The two initial one-stream campaigns are
independent repetitions. Later campaigns contribute one block per adapter and
1/2/4-stream setting under the default or application-labeled condition. In
the comparisons recorded at $-106$~dBm, achieved aggregate
client rate was 1.320--5.743~Mbit/s. The $-120$-dBm summaries reached at
most 0.322~Mbit/s and include streams that produced no completed client
summary. The analysis uses achieved rate and preserves the offered rate as the
load-generator setting.

The TDD campaign changed the profile in the sequence 70/20/10, 40/40/20, and
70/20/10. Each retained block began after fresh stationary GNSS, a successful
application preflight, and 180~s or 230~s of modem history. An operator pause
interrupted one 40/40/20 condition after 142 diagnostic 10-KiB TCP cycles; the
clean replacement matrix began after the pause. The final comparison retains
500 validated exchanges for every combination of direction, adapter, profile,
and 1-, 10-, 100-, or 500-KiB object, plus three validated 50-MiB transfers per
profile and direction. The 142 interrupted cycles do not enter the estimates.

Every issued request in a retained primary condition remains in its
denominator, including missing, timed-out, late, and rejected requests.
Response p50, p95, and p99 use only matching responses received before the
configured timeout. The aborted first multiclient run, the incomplete live
fourth multiclient run, partial or stalled sender files replaced by clean
collections, and never-started conditions are excluded from the completion
envelope. The raw large-datagram UDP diagnostic is evaluated in the adapter
comparison but is not pooled into this envelope. These rules preserve the
declared count of a shortened retained condition while preventing an aborted
or superseded file from changing a primary estimate.

\end{document}